\documentclass[10pt,twocolumn,letterpaper]{article}

\usepackage{wacv}              

\usepackage{graphicx}
\usepackage{amsmath}
\usepackage{amssymb}
\usepackage{booktabs}
\usepackage{tabularx}
\usepackage{tikz}
\usepackage{pgfplots}
\pgfplotsset{compat=1.18}
\usetikzlibrary{positioning}

\definecolor{wacvblue}{rgb}{0.21,0.49,0.74}
\usepackage[breaklinks,colorlinks,allcolors=wacvblue]{hyperref}

\def\wacvPaperID{*****} 
\def\confName{WACV}
\def\confYear{2027}

\begin{document}
\raggedbottom
\title{BuildScale: Sense, Infer, Propagate -- A Multimodal Framework for Large-Scale Building Attribute Mapping}

\author{Haoyan Wang \qquad Hao Cheng \qquad Xishun Liao\thanks{Corresponding author.}\\
University of Central Florida\\
Orlando, Florida, USA\\
{\tt\small haoyan.wang@ucf.edu, hao.cheng@ucf.edu, xishun.liao@ucf.edu}}
\maketitle

\begin{abstract}
Building-level semantic attributes are essential for urban analysis, yet existing labels remain sparse, limiting conventional supervised learning approaches. Vision--language models (VLMs) can infer building attributes from imagery, but exhaustive inference is computationally expensive, while naively propagating noisy predictions risks introducing labeling errors. We introduce BuildScale, a reliability-aware sparse-to-dense framework that uses VLM predictions as selective supervision for large-scale building attributes mapping. BuildScale estimates the correctness of street-view VLM predictions through a learned reliability model combining answer-space confidence, support from overhead imagery, and OpenStreetMap (OSM) priors. Trained on a small targeted human-audited set, the reliability model selects trustworthy non-residential pseudo-labels to supervise the refinement stage of a hierarchical geospatial classifier, while broader VLM supervision supports residential/non-residential discrimination. At inference, valid street-view VLM predictions are retained regardless of their reliability scores, while a lightweight geospatial model provides predictions for buildings without usable street-view observations. Across seven spatially held-out areas in Orange County, Florida, BuildScale achieves a building-function macro-F1 of 0.536 on 5,479 expert-annotated buildings, outperforming naive pseudo-label propagation (0.464), exhaustive VLM inference (0.428), and OSM-only learning (0.364). As an auxiliary task, sparse-to-dense floor-count estimation achieves a Spearman correlation of 0.550 with LiDAR-derived building height for buildings without street-view imagery. We further release a multi-source building dataset and benchmark with aligned imagery, geographic attributes, reference annotations, and a common evaluation protocol. Source code is available at: \url{https://github.com/whyan2000/BuildScale}.
\end{abstract}

\vspace{-10pt}
\section{Introduction}
\label{sec:intro}

Building-level semantic information supports a wide range of urban applications, including land-use mapping, building stock assessment, urban morphology analysis, and city planning \cite{Du2015Semantic,Biljecki2023Quality}. Yet such information remains incomplete at scale. OpenStreetMap (OSM) provides extensive building footprints in many cities, but semantic attributes such as building function, type, and number of stories are often sparse, inconsistent, or geographically uneven. Manual annotation from imagery can produce higher-quality labels, but it is costly and difficult to scale across large and heterogeneous urban environments.

Existing geospatial data sources provide complementary but uneven evidence for building characterization. OSM offers broad spatial coverage and structured geographic context, but its semantic content depends heavily on local mapping activity. Street-view imagery captures fine-grained semantic information, while its coverage is incomplete, and prediction reliability varies across buildings, especially when buildings are occluded or poorly observed. In contrast, overhead imagery provides more spatially extensive coverage and reveals roof geometry and surrounding land use, but often lacks the facade-level evidence needed for fine-grained functional interpretation. LiDAR and administrative records can provide accurate geometric or contextual information, but are not uniformly available across regions. These differences motivate a \emph{multi-source} approach that combines heterogeneous observations rather than treating them as interchangeable.

Recent advances in vision--language models (VLMs) offer a promising alternative to conventional supervised approaches that require manually annotated data and task-specific models~\cite{Kang2018Building,Ramalingam2023BuildingUsage}, while semi-supervised methods still depend on labeled seed data and retraining~\cite{Li2025FineGrained}. By transferring semantic knowledge across tasks and domains, pretrained VLMs support zero-shot or weakly supervised building attribute inference from visual observations~\cite{Pan2024ZeroShot,Huang2024ZeroShotUrban}. Recent studies have further demonstrated the potential of combining street-view imagery, overhead imagery, and geographic context with large pretrained models~\cite{Zhang2025CMAB,Li2026BuildingMultiView,Liang2025OpenFACADES}. However, VLM predictions vary in reliability across urban tasks, visual conditions, and modalities~\cite{Ro2025UrbanReasoning,Shabrina2026AIHuman,Su2026BuildingSense,Tan2026SeeingCity}, while exhaustive inference at city scale incurs substantial computational costs~\cite{Zhang2025CMAB,Yao2026BuiltEnvironment}. Given the limited coverage of street-view imagery and the availability of computationally efficient geospatial features, reliable VLM predictions from a small subset of buildings could instead provide supervision for large-scale inference. The key challenge is therefore to determine which sparse VLM predictions can be trusted and how to propagate that reliable supervision to buildings without usable street-view observations, while limiting the spread of erroneous pseudo-labels.

\begin{figure*}[!t]
    \centering
    \includegraphics[
        width=0.9\textwidth,
        trim={1cm 5cm 1cm 6cm},
        clip
    ]{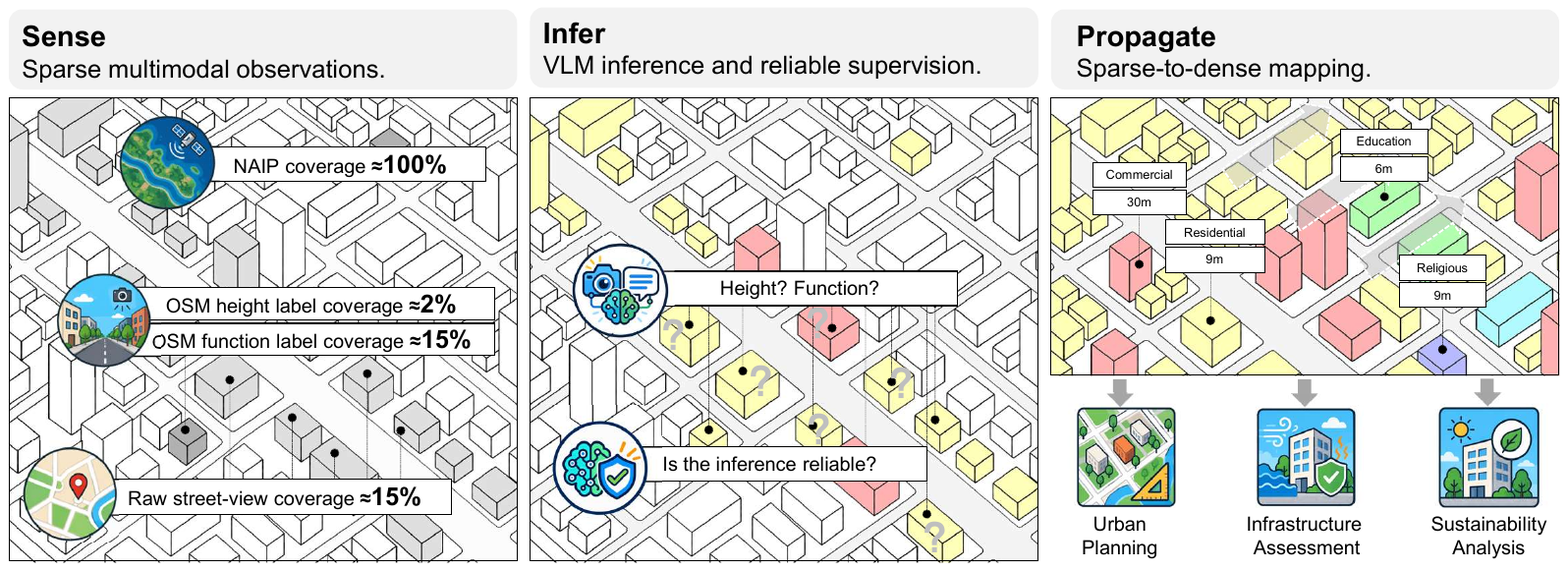}
    \caption{
    Overview of the proposed \emph{Sense--Infer--Propagate} framework.
    Multi-source building observations are aligned (\textbf{Sense}),
    VLM predictions are evaluated for reliability and selected for downstream supervision
    (\textbf{Infer}), and reliable pseudo-labels supervise
    large-scale geospatial propagation (\textbf{Propagate}).
    }
    \label{fig:overview}
\end{figure*}

To address these requirements, we introduce BuildScale, a reliability-aware, multi-source framework for scalable building semantic inference, as illustrated in Fig.~\ref{fig:overview}. The framework aligns structured geospatial information with street-view and overhead imagery and applies a multimodal VLM to only a selected subset of buildings to infer semantic attributes. Its outputs are treated as candidate pseudo-labels rather than ground truth. For building-function inference, BuildScale estimates pseudo-label reliability from answer-space confidence, overhead-image support, and OSM-prior support. Selected predictions then supervise a lightweight geospatial model that propagates semantic information to buildings without VLM observations. This sparse-to-dense design retains the semantic flexibility of foundation models while shifting most area-wide inference to computationally efficient geospatial learning.

The main contributions of this work are:

\noindent\textbf{(i) Multi-source, reliability-aware building inference.}
We introduce a framework that integrates structured geospatial data, street-view imagery, and overhead imagery to identify reliable VLM-derived semantic labels for building characterization.

\noindent\textbf{(ii) Cost-efficient sparse-to-dense mapping.}
We use sparse, reliable VLM supervision to train lightweight geospatial models for area-wide inference, reducing dependence on exhaustive VLM querying.

\noindent\textbf{(iii) An open multi-source building dataset and benchmark.}
We release aligned building-level geospatial attributes, street-view imagery, overhead imagery, expert reference annotations, and an evaluation protocol for studying multi-source semantic building inference.

\section{Related Work}
\label{sec:related}

\subsection{Building-Level Attribute Inference}

Building-level semantic inference has traditionally relied on supervised models using street-view imagery, overhead imagery, and GIS data. Kang et al.~\cite{Kang2018Building} demonstrated building classification by associating geotagged street-view imagery with building footprints, while Ramalingam and Kumar~\cite{Ramalingam2023BuildingUsage} developed a street-view-based pipeline for building detection and usage classification. Semi-supervised approaches reduce annotation requirements by leveraging limited labeled samples and spatial information~\cite{Li2025FineGrained}. Recent studies have also integrated multiple geospatial sources and spatial relationships for building-function classification~\cite{Xie2022Building,Kong2024Graph}. However, these methods generally depend on task-specific training and labeled supervision.

Sparse supervision has further been explored for large-scale building attribute inference. Li et al.~\cite{Li2023Height} generated building-height pseudo-labels from street-view imagery and combined them with OSM features to train downstream regression models. More recent systems, including CMAB~\cite{Zhang2025CMAB}, OpenFACADES~\cite{Liang2025OpenFACADES}, and BuildingMultiView~\cite{Li2026BuildingMultiView}, have expanded building characterization through multi-source imagery and pretrained models. These studies demonstrate the feasibility of enriching building inventories with limited observations, although data coverage and computational requirements remain important considerations.

\subsection{Vision--Language Models for Building Understanding}

Pretrained vision--language models (VLMs) offer flexible building attribute inference by transferring semantic knowledge across tasks and domains. Pan et al.~\cite{Pan2024ZeroShot} and Huang et al.~\cite{Huang2024ZeroShotUrban} demonstrated zero-shot approaches for extracting building and urban attributes, while Yao et al.~\cite{Yao2026BuiltEnvironment} investigated multimodal large language models for built-environment assessment.

However, VLM performance depends on visual evidence and evaluation conditions. Street-view imagery provides facade-level details but may suffer from occlusion and incomplete coverage, while overhead imagery offers complementary spatial context~\cite{Su2026BuildingSense}. Urban VLM evaluations reveal substantial performance variation across tasks, attributes, and contextual settings~\cite{Ro2025UrbanReasoning,Shabrina2026AIHuman,Tan2026SeeingCity}. Furthermore, exhaustive VLM inference over large building inventories can incur substantial computational costs~\cite{Zhang2025CMAB,Yao2026BuiltEnvironment}. These limitations motivate the selective use of VLM predictions as supervision rather than treating every output as an equally reliable final label.

\subsection{Pseudo-Labeling and Selective Supervision}

Pseudo-labeling enables predictions from pretrained models to supervise lightweight downstream learners, but erroneous labels can degrade model performance. Guo et al.~\cite{Guo2017Calibration} demonstrated that neural network confidence scores can be poorly calibrated, while SelectiveNet~\cite{Geifman2019SelectiveNet} introduced selective prediction to balance predictive risk and coverage. ST++~\cite{Yang2022ST} further demonstrated that selecting reliable pseudo-labels based on prediction stability can improve semi-supervised learning.

Beyond confidence-based selection, multimodal reliability can be assessed through the relationship between predictions and visual evidence. Studies on explanation faithfulness~\cite{Wu2024Faithfulness,Song2026AttentionFaithfulness} and multimodal perturbation~\cite{Moll2026ReasoningFaithfulness} investigate whether model outputs are supported by relevant observations. However, such assessments may require additional model evaluations, increasing computational costs.

While previous studies have explored sparse supervision for building inference and selective pseudo-labeling in general vision tasks, their integration for reliability-aware VLM supervision in large-scale building attribute inference remains insufficiently studied. BuildScale connects these directions by estimating the reliability of VLM-generated building labels using confidence, cross-modal evidence, and geospatial priors, then using selected pseudo-labels to supervise lightweight models for large-scale attribute inference.

\section{Methodology}
\label{sec:method}

\subsection{Problem Formulation and Overview}

Let $\mathcal{B}=\{b_i\}_{i=1}^{N}$ denote the building inventory, where each building has map-wide geospatial features $\mathbf{x}_i$ derived from OSM, geometry, and neighborhood context. Our goal is to infer building function $y_i\in\mathcal{C}=\{\mathrm{RES}\}\cup\mathcal{C}_{\mathrm{NR}}$, comprising residential use and seven non-residential classes.

\begin{figure*}[!t]
    \centering
    \includegraphics[
        width=\textwidth,
        trim={1.5cm 4cm 1cm 4cm},
        clip
    ]{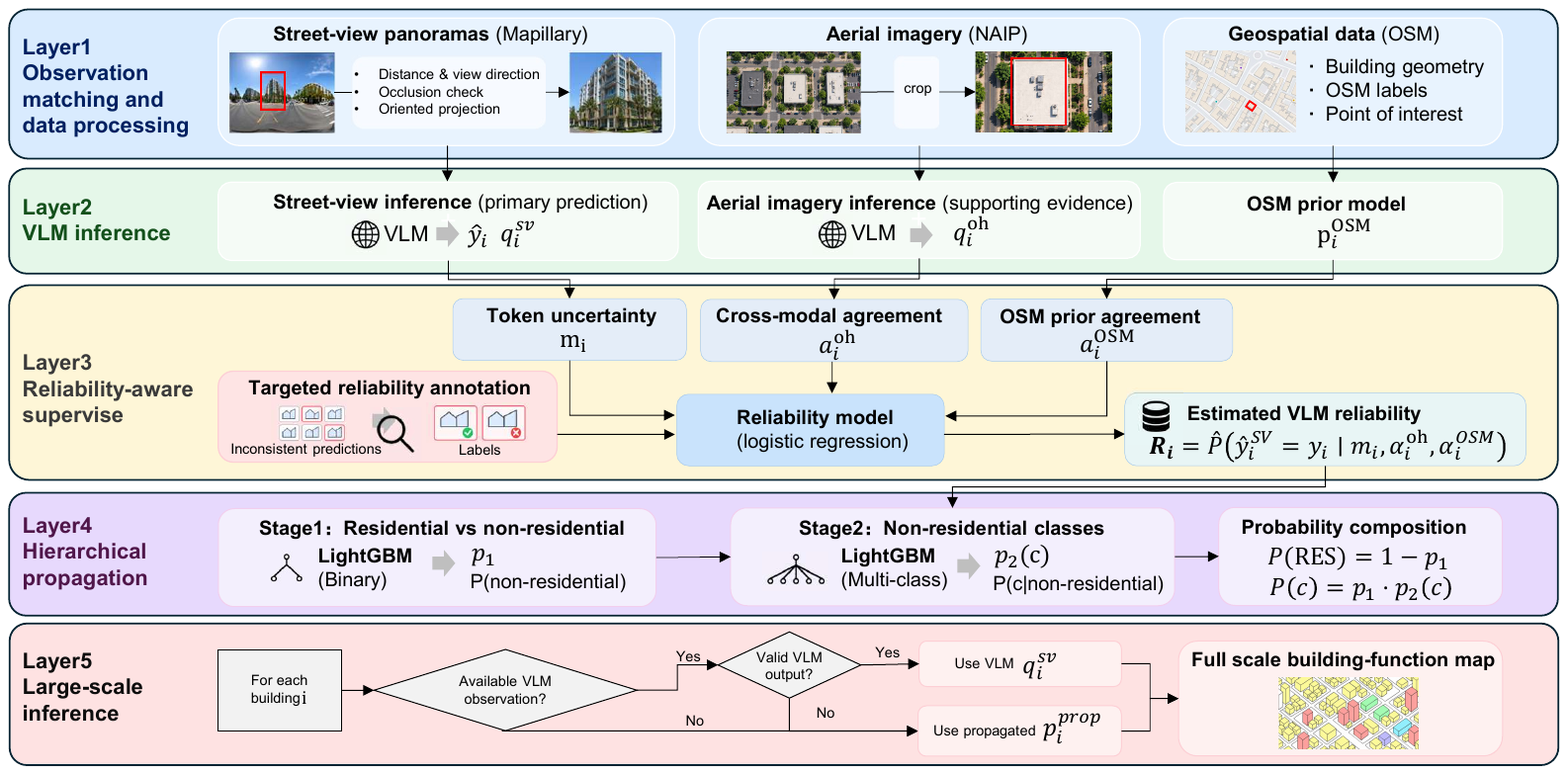}
    \caption{Overview of BuildScale. Street-view VLM predictions provide candidate labels, while overhead predictions and OSM priors support reliability estimation. Reliable non-residential pseudo-labels supervise hierarchical geospatial propagation. Final predictions combine valid street-view VLM outputs with propagated probabilities.}
    \label{fig:framework}
\end{figure*}

BuildScale follows a five-layer sparse-to-dense framework (Fig.~\ref{fig:framework}) that combines sparse multimodal VLM inference, reliability-aware pseudo-labeling, and hierarchical geospatial propagation for area-wide building attribute mapping. We distinguish visual coverage, VLM query rate, and reliable pseudo-label coverage to separately evaluate imagery availability, inference cost, and supervision quality.

\subsection{Multi-Source Observation Matching and Sparse VLM Inference}

For each building, OSM footprints, geometric attributes, semantic tags, and neighborhood features form the geospatial representation $\mathbf{x}_i$. Street-view panoramas are matched to building footprints using camera location, viewing direction, distance, and visibility constraints, then projected into building-centered cylindrical views. Corresponding overhead images are cropped using building footprints.

Only a subset $\mathcal{Q}\subseteq\mathcal{B}$ with usable street-view observations is queried. Separate VLM prompts produce normalized class distributions $\mathbf{q}^{\mathrm{sv}}_i$ and $\mathbf{q}^{\mathrm{oh}}_i$ for street-view and overhead imagery, respectively, with an additional response option for unobservable buildings. For valid street-view observations, the candidate pseudo-label is $\hat{y}_i=\arg\max_{c\in\mathcal{C}}q^{\mathrm{sv}}_i(c)$. Overhead predictions serve as supporting evidence rather than competing labels.

\subsection{Reliability-Aware Pseudo-Label Selection}

We estimate pseudo-label reliability using three complementary signals:

\begin{equation}
\begin{aligned}
m_i &= q_i^{\mathrm{sv}}(c_{(1)})-q_i^{\mathrm{sv}}(c_{(2)}),\\
a_i^{\mathrm{oh}} &= q_i^{\mathrm{oh}}(\hat{y}_i),\\
a_i^{\mathrm{OSM}} &= p_i^{\mathrm{OSM}}(\hat{y}_i),
\end{aligned}
\label{eq:reliability-signals}
\end{equation}

where $m_i$ is the answer-space confidence margin between the two most probable classes, $a_i^{\mathrm{oh}}$ measures overhead support, and $a_i^{\mathrm{OSM}}$ measures support from an OSM-based classifier. OSM probabilities are generated out-of-fold to avoid information leakage during reliability-model training.

A lightweight logistic regression model estimates

\begin{equation}
R_i=P\left(\hat{y}_i=y_i\mid
m_i,a_i^{\mathrm{oh}},a_i^{\mathrm{OSM}}\right).
\label{eq:reliability-score}
\end{equation}

Using a targeted human-verified set $\mathcal{A}$, the model is trained with weighted binary cross-entropy:

\begin{equation}
\mathcal{L}_R=-\sum_{i\in\mathcal{A}}w_i
\left[z_i\log R_i+(1-z_i)\log(1-R_i)\right],
\label{eq:reliability-loss}
\end{equation}

where $z_i=\mathbb{I}[\hat{y}_i=y_i]$ and $w_i$ is the inverse verification-sampling probability. Separate reliability models are fitted for residential and non-residential predictions. The resulting $R_i$ controls pseudo-label selection rather than replacing the predicted class.

\subsection{Hierarchical Sparse-to-Dense Propagation}

A lightweight geospatial model predicts building function from map-wide features $\mathbf{x}_i$, using existing OSM labels and VLM-generated pseudo-labels. OSM labels take precedence where available.

To address residential class dominance, we use two LightGBM stages~\cite{Ke2017LightGBM}. The first predicts the non-residential probability $p_{1,i}=P(y_i\neq\mathrm{RES}\mid\mathbf{x}_i)$ using all available OSM and VLM training labels. The second predicts the conditional non-residential distribution $p_{2,i}(c)=P(y_i=c\mid y_i\neq\mathrm{RES},\mathbf{x}_i)$, retaining all OSM-labeled non-residential samples but only VLM-derived labels satisfying $R_i\geq\tau$.

The final propagated probabilities are

\begin{equation}
\begin{aligned}
P_i(\mathrm{RES}) &= 1-p_{1,i},\\
P_i(c) &= p_{1,i}p_{2,i}(c),
\quad c\in\mathcal{C}_{\mathrm{NR}}.
\end{aligned}
\label{eq:propagation-probabilities}
\end{equation}

Together, these define $\mathbf{p}^{\mathrm{prop}}_i$. Reliability filtering thus targets noisy minority-class supervision while preserving broader training coverage in the first stage.

\subsection{Hybrid Area-Wide Inference}

Final inference combines direct street-view predictions with geospatial propagation:

\begin{equation}
\widehat{\mathbf{p}}_i=
\begin{cases}
\mathbf{q}^{\mathrm{sv}}_i,
& i\in\mathcal{Q}\text{ with a valid VLM response},\\
\mathbf{p}^{\mathrm{prop}}_i,
& \text{otherwise}.
\end{cases}
\label{eq:hybrid-inference}
\end{equation}

Thus, reliability filtering governs downstream supervision, while valid direct VLM predictions are retained regardless of their reliability scores. Buildings without usable VLM predictions receive propagated probabilities, yielding complete building-level function inference with limited VLM usage.
\section{Experimental Setup}
\label{sec:experiments}

\subsection{Study Area and Multi-Source Data}

We evaluate BuildScale in Orange County, Florida, using 364,437 OSM building footprints~\cite{Haklay2008OSM}. Of these, 55,963 (15.4\%) contain building-function labels, and 6,964 (1.9\%) provide floor-count information through \texttt{building:levels} or convertible height attributes. Existing labels are preserved as seed supervision.

Visual data include 78,185 Mapillary street-view panoramas~\cite{Mapillary2024} and 2023 NAIP aerial imagery~\cite{USDA2025NAIP}. Panoramas are matched to buildings using camera geometry and occlusion checks, yielding 36,488 buildings (10.0\%) with usable street-view observations. Each panorama is projected into a building-centered cylindrical crop, while NAIP imagery provides overhead views with target footprints highlighted.

For floor-count evaluation, USGS 3DEP LiDAR~\cite{USGS2024_3DEP} provides independent reference measurements, derived from the 95th percentile of class-6 building points within each footprint. LiDAR is excluded from training and inference.

\subsection{Reference Labels and Evaluation Areas}

We select seven spatially held-out $2\times2$~km evaluation areas covering diverse urban contexts: downtown Orlando, an industrial district, a residential area, the Universal Orlando tourism district, a university campus, and two randomly sampled areas.

Building functions are manually annotated using NAIP imagery, available Mapillary observations, and map context. After excluding invalid footprints and uncertain cases, the benchmark contains 5,479 buildings across six classes (RES, COM, ACC, EDU, REL, GOV) from the county-wide eight-class taxonomy. Industrial/warehouse uses follow the Hazus commercial-warehouse definition~\cite{FEMA2022Hazus}, while agricultural buildings are absent. Among the annotated buildings, 984 have usable street-view imagery and 4,495 rely on propagation.

For floor-count evaluation, 5,414 buildings have valid LiDAR measurements after excluding invalid or boundary-truncated footprints. Of these, 922 have valid numeric street-view VLM predictions, while 4,492 rely on propagation. Since incomplete rooftop returns may underestimate the height of tall buildings, we evaluate floor-count predictions using rank correlation rather than treating LiDAR-derived heights as exact floor counts.

\subsection{Evaluation Protocol and Baselines}

We use leave-one-area-out evaluation. In each fold, one complete evaluation area is held out for testing, while labeled buildings from the remaining areas are used for training. LightGBM experiments are repeated with five random seeds affecting spatial validation splits and bagging.

For building function, macro-F1 is the primary metric due to strong class imbalance. We additionally report accuracy, 15-bin expected calibration error (ECE), Brier score, and accuracy and coverage for predictions with confidence above 0.9. Uncertainty in macro-F1 differences is estimated using 2,000 stratified building-level bootstrap samples. Area-level bootstrap resampling is also reported as a sensitivity analysis. We compare the following principal baselines:

\begin{table}[h]
\centering
\caption{Comparison of inference strategies.}
\label{tab:baselines}
\small
\begin{tabularx}{\columnwidth}{@{}lX@{}}
\toprule
\textbf{Method} & \textbf{Strategy} \\
\midrule
OSM-only & Geospatial model trained on OSM labels. \\

Naive propagation & OSM + unfiltered VLM pseudo-labels. \\

Full VLM & Street-view VLM if available; overhead VLM otherwise. \\

Overhead-only VLM & overhead VLM for all buildings. \\

Two-stage propagation & Hierarchical model: no filtering, $p_{\max}$, or reliability $R$. \\

VLM-first + naive & Direct street-view VLM + naive propagation. \\

BuildScale & Direct street-view VLM + reliability-aware two-stage propagation. \\
\bottomrule
\end{tabularx}
\end{table}

Additional routing ablations test whether the reliability score should also determine whether a direct VLM prediction is retained at inference time.

For floor-count estimation, the primary metric is Spearman correlation between the predicted expected floor count and LiDAR building height. This choice evaluates whether predicted building heights are correctly ordered while avoiding unsupported assumptions about a fixed conversion between LiDAR height and number of floors.

\subsection{Implementation Details}

VLM inference uses Qwen3.6-27B~\cite{Qwen2026Qwen36} in bfloat16 precision on a single NVIDIA H100 GPU, with reasoning disabled and greedy decoding. Building function is formulated as a constrained multiple-choice task, with an additional visibility option for street-view queries. Overhead imagery is queried independently to provide cross-modal evidence for reliability estimation.

Median inference time is 1.93~s per street-view query and 1.41~s per overhead query. Querying both modalities for all 36,488 street-view-covered buildings requires approximately 33.9 GPU hours. The full-county VLM cost is estimated from these measured runtimes because exhaustive inference was not directly executed.

For reproducibility, street-view inputs are $640\times1000$
cylindrical crops with a $90^\circ$ horizontal field of view,
a $140^\circ$ vertical field of view, and a $15^\circ$ upward
pitch. Verification reuses the same prompts and decoding
settings, changing only the input image. Masking removes
the target-building region with a $3^\circ$ angular margin,
while blind queries use all-black images. View-consistency
tests use alternative panoramas, prioritizing viewpoints
within 40~m and differing by at least $25^\circ$.
The verification audit covers 2,336 buildings
(6,840 queries), with accuracy-related signals evaluated
on 942 reference-labeled buildings.

The reliability model uses separate logistic regressions for VLM-predicted residential and non-residential buildings. It is trained on 599 targeted human audits collected outside the seven evaluation areas, of which 574 provide usable labels, with inverse-probability weighting to correct for targeted sampling. Pseudo-labels are retained when $R_i \geq 0.5.$ This threshold is fixed before evaluation.

Downstream propagation uses LightGBM with learning rate 0.05, 63 leaves, minimum 20 samples per leaf, feature and bagging fractions of 0.8, and $\ell_2$ regularization of 1. Models are trained for up to 2,000 rounds with early stopping after 50 rounds, using 10\% of spatial $2\times2$~km grid cells for validation and inverse-square-root class weighting. Reliability estimation and propagation run on CPUs within minutes at county scale, making VLM inference the dominant computational cost.

\section{Results and Analysis}
\label{sec:results}

\subsection{Building-Function Mapping}

\begin{table}[t]
  \centering
  \caption{Building-function performance on 5,479 buildings. Macro-F1 reports mean $\pm$ SD over five seeds; Full VLM is deterministic.}
  \small
  \setlength{\tabcolsep}{3pt}
  \begin{tabular*}{\columnwidth}{@{\extracolsep{\fill}}lcccc@{}}
    \toprule
    Method & Macro-F1 & Acc. & ECE & Brier \\
    \midrule
    OSM-only & $0.364\pm0.023$ & 0.589 & 0.141 & 0.562 \\
    Full VLM & 0.428 & 0.786 & 0.031 & 0.271 \\
    Naive propagation & $0.464\pm0.016$ & 0.867 & 0.029 & 0.191 \\
    Two-stage, no filter & $0.483\pm0.008$ & 0.881 & 0.025 & 0.181 \\
    Two-stage + $p_{\max}$ & $0.489\pm0.008$ & 0.880 & 0.027 & 0.180 \\
    Two-stage + $R$ & $0.498\pm0.010$ & 0.880 & 0.029 & 0.179 \\
    VLM-first + naive & $0.499\pm0.016$ & 0.871 & 0.025 & 0.185 \\
    \textbf{BuildScale} & $\mathbf{0.536\pm0.010}$ & \textbf{0.882} & 0.029 & \textbf{0.176} \\
    \bottomrule
  \end{tabular*}
 
  \label{tab:use-main}
\end{table}

Table~\ref{tab:use-main} shows that naive propagation already outperforms both OSM-only supervision and exhaustive VLM inference (macro-F1: 0.464 vs.\ 0.364 and 0.428). Two-stage propagation raises macro-F1 to 0.483, and reliability filtering further improves it to 0.498. On the 4,495 buildings without street view, reliability-aware propagation improves macro-F1 from 0.465 to 0.503 across all five seeds.

Direct street-view inference remains stronger on observed buildings (macro-F1: 0.632), motivating the hybrid strategy. BuildScale reaches 0.536 overall, exceeding naive propagation by $+0.072$ (95\% building-bootstrap CI: $[0.033,0.118]$) and Full VLM by $+0.107$ ($[0.071,0.144]$). On the 1,320 non-residential buildings, it achieves 0.489, versus 0.418 and 0.429, respectively. Area-bootstrap intervals are wider and often cross zero, so these gains should not be interpreted as uniform across areas.

\begin{figure*}[t]
    \centering
    \includegraphics[
        width=0.85\textwidth,
        trim=0cm 0cm 0cm 0cm,
        clip
    ]{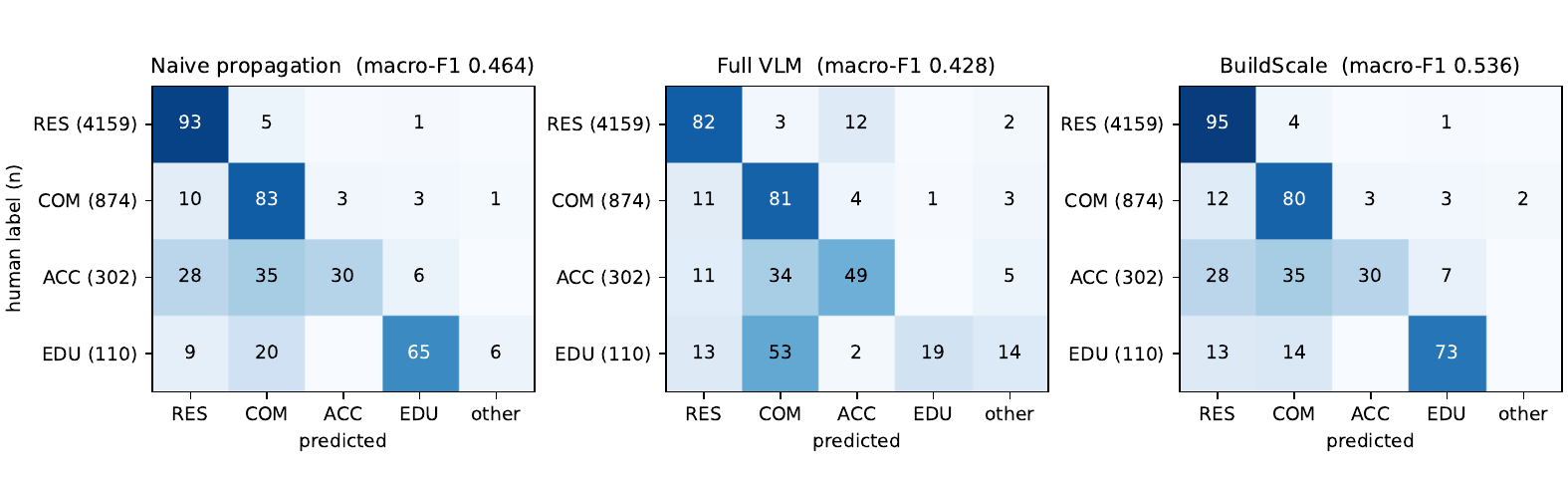}
    \caption{Row-normalized confusion matrices for three methods.
Rows show human-annotated classes (sample counts in parentheses);
columns show predictions, with values in percentages.
RES: residential; COM: commercial; ACC: accessory structures;
EDU: educational; Other: remaining classes.
Macro-F1 includes all six classes, including REL and GOV.}
    \label{fig:confusion}
\end{figure*}

Figure~\ref{fig:confusion} compares class-level confusion patterns
across the four major building-function classes (RES, COM, ACC, and EDU).
Relative to naive propagation, BuildScale improves RES recall from
93\% to 95\% and EDU recall from 65\% to 73\%, while COM recall
slightly decreases from 83\% to 80\% and ACC recall remains at 30\%.
Although Full VLM achieves higher ACC recall (49\%), it misclassifies
518 residential buildings as ACC, resulting in substantially lower
ACC precision (0.211) than BuildScale (0.678).
These results suggest that BuildScale achieves a more favorable
balance across major classes rather than uniformly improving every
category. Low-support classes (REL and GOV) are excluded from the
visualization but retained in the six-class macro-F1 evaluation.

\begin{figure*}[t]
    \centering
    \includegraphics[width=\textwidth]{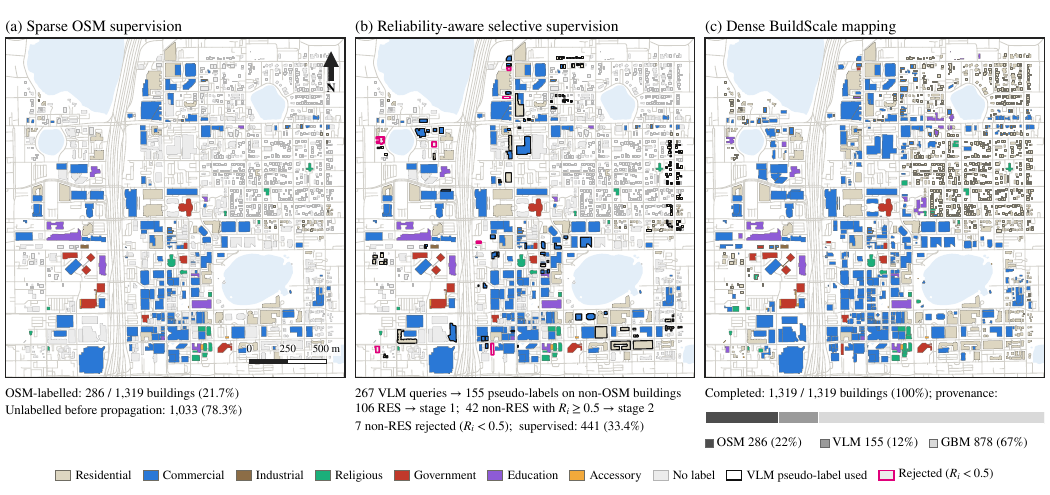}
    \caption{Sparse-to-dense building-function mapping in downtown Orlando using the county-wide deployment model.}
    \label{fig:sparse_dense}
\end{figure*}

Figure~\ref{fig:sparse_dense} illustrates the county-wide deployment pipeline within downtown Orlando, rather than the held-out evaluation fold. Among 1,319 buildings, 286 (21.7\%) have existing OSM function labels. Of 267 buildings queried by the street-view VLM, 155 lack OSM function labels. Their predictions comprise 106 residential and 49 non-residential labels, all used for first-stage training; 42 of the non-residential predictions additionally pass reliability filtering and supervise the second stage. The final map achieves complete attribute coverage by preserving 286 OSM labels, retaining 155 direct VLM predictions, and filling the remaining 878 buildings through geospatial propagation.

\subsection{Scalability and VLM Query Budget}

\begin{figure}[t]
    \centering
    \includegraphics[width=\linewidth]{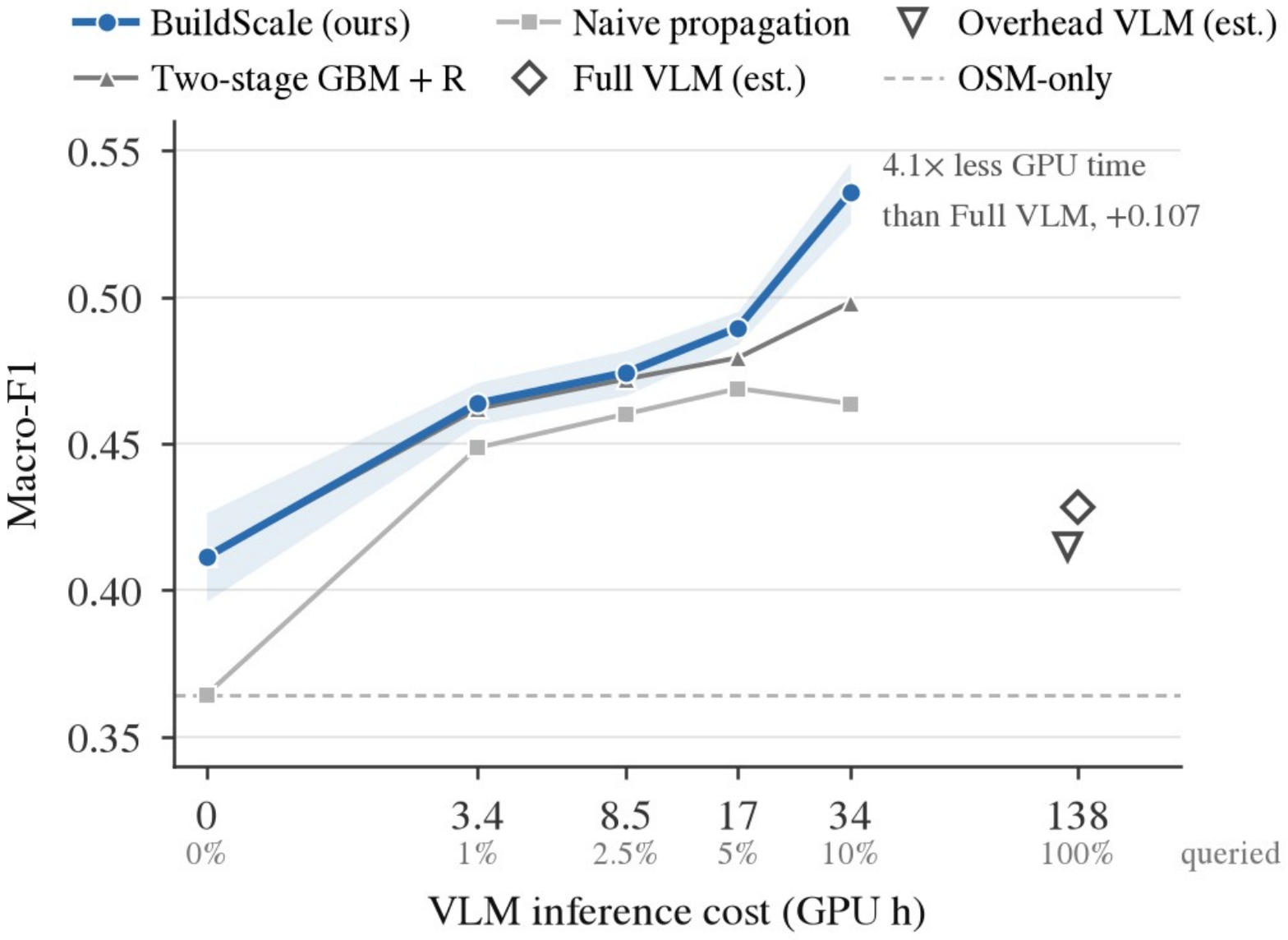}
    \caption{Performance--cost trade-off for building-function mapping. 
    BuildScale achieves higher macro-F1 with substantially lower VLM inference cost than exhaustive VLM baselines.}
    \label{fig:cost_curve}
\end{figure}

Figure~\ref{fig:cost_curve} varies the queried subset while retaining the same pipeline. Querying only 3,649 buildings (1\% of the county inventory) achieves 0.464 macro-F1 in 3.4 GPU h, already exceeding Full VLM (0.428). Querying all 36,488 street-view-covered buildings reaches 0.536 with 33.8 GPU h and approximately 125.6M tokens, versus an estimated 137.6 GPU h and 486.3M tokens for Full VLM: about 75\% less GPU time and 74\% fewer tokens. Each selected building is queried in both modalities.

Costs use measured generation runtimes and estimated token counts; exhaustive county-wide costs are extrapolated, not directly executed. CPU-based reliability estimation and propagation take approximately two minutes. With no VLM queries, two-stage OSM-only propagation reaches 0.411, separating the architectural gain from sparse visual supervision.

\subsection{Pseudo-Label Reliability}

\begin{table}[t]
  \centering
  \caption{AUROC for identifying correct VLM pseudo-labels. Non-RES denotes street-view VLM-predicted non-residential buildings.}
  \small
  \begin{tabular*}{\columnwidth}{@{\extracolsep{\fill}}lcc@{}}
    \toprule
    Reliability signal & All & Non-RES \\
    \midrule
    Answer-space margin & 0.918 & 0.737 \\
    Overhead support & 0.842 & 0.780 \\
    OSM-prior support & 0.804 & 0.762 \\
    Overhead agreement & 0.722 & 0.703 \\
    Camera distance & 0.402 & 0.425 \\
    Occlusion ratio & 0.460 & 0.467 \\
    \bottomrule
  \end{tabular*}

  \label{tab:reliability}
\end{table}

Although 94.4\% of 942 evaluated street-view pseudo-labels are correct, 30 of 159 non-residential predictions are wrong. Answer-space margin is the strongest individual signal overall, while overhead and OSM-prior support are particularly informative for non-residential predictions (Table~\ref{tab:reliability}). Combining these signals increases non-residential AUROC from 0.719 ($p_{\max}$) to 0.802 and reduces Brier score from 0.1352 to 0.1129. However, the downstream gain over confidence filtering is only 0.009 macro-F1 (95\% CI: $[-0.004,0.025]$), providing no clear evidence of superiority.

Targeted audits identify 222 errors among 574 usable annotations (38.7\%), compared with an inverse-probability-weighted background estimate of 2.7\%. Costlier perturbation audits do not outperform answer-space margin on non-residential predictions (AUROC: 0.625--0.670 vs.\ 0.737).

\subsection{Building Floor-Count Estimation}

\begin{table}[t]
  \centering
  \caption{Spearman correlation of floor-count scores with LiDAR heights. SV denotes street view; q-map is ranking-only and excluded from the released dataset.}
  \small
  \setlength{\tabcolsep}{4pt}
  \begin{tabular*}{\columnwidth}{@{\extracolsep{\fill}}lccc@{}}
    \toprule
    Method & All & No SV & With SV \\
    \midrule
    OSM-only & 0.467 & 0.476 & 0.385 \\
    Full VLM & 0.284 & 0.201 & \textbf{0.634} \\
    Naive propagation & 0.481 & 0.488 & 0.465 \\
    Two-stage & 0.486 & 0.490 & 0.480 \\
    + masked neighbors + filter & 0.542 & \textbf{0.550} & 0.520 \\
    VLM-first + masked neighbors & 0.533 & \textbf{0.550} & \textbf{0.634} \\
    VLM-first q-map + filter & \textbf{0.559} & \textbf{0.550} & 0.629 \\
    \bottomrule
  \end{tabular*}
 
  \label{tab:floors}
\end{table}

Street-view VLM estimates correlate well with LiDAR height (0.634), but overhead-only estimates are weaker (0.201; Table~\ref{tab:floors}). Without street view, masking labeled neighbors to match deployment-time distances raises two-stage correlation from 0.490 to 0.542; confidence filtering further increases it to 0.550. Quantile mapping of direct VLM scores to the propagated distribution gives the best overall ranking correlation (0.559), using neither LiDAR nor human labels. This ranking-only transformation is excluded from the release, which retains unmodified VLM outputs.

\subsection{County-Wide Attribute Completion}

BuildScale completes attributes for all 364,437 OSM buildings in Orange County, preserving existing values and filling gaps first with usable street-view VLM predictions, then propagation. For building function, 55,963 values come from OSM, 28,170 from VLMs, and 280,304 from propagation; the corresponding floor-count totals are 6,964, 34,601, and 322,872. Each value retains its provenance.

\section{Conclusion}
\label{sec:conclusion}

We presented \textbf{BuildScale}, a multi-source sparse-to-dense framework for scalable building-level semantic mapping. Rather than treating VLM predictions as final labels or applying a multimodal model exhaustively to every building, BuildScale uses sparse visual inference as semantic supervision and propagates reliable pseudo-labels through lightweight geospatial models. This design explicitly accounts for the complementary coverage and information content of OSM, street-view imagery, and overhead imagery while keeping expensive VLM inference limited to a small subset of the building inventory.

Across seven held-out urban areas in Orange County, BuildScale achieves a macro-F1 of 0.536 for building-function mapping, outperforming both naive pseudo-label propagation (0.464) and exhaustive full-VLM inference (0.428). Reliability-aware two-stage propagation is particularly beneficial for buildings without street-view imagery, improving macro-F1 from 0.465 to 0.503. The efficiency gains are equally important: querying only 1\% of the county-wide building inventory requires approximately 3.4 GPU hours and already exceeds the performance of exhaustive VLM inference, whose cost is estimated at approximately 137.6 GPU hours.

The same sparse-to-dense principle also extends to floor-count estimation, where correcting the train--test mismatch in neighborhood-height availability improves propagation for buildings without street-view observations. Applying the final pipeline to all 364,437 buildings produces a complete county-wide building attribute dataset in which existing OSM values are preserved and missing attributes are filled using direct VLM predictions or propagated estimates.

The current study is limited to a single county, and modality usefulness varies by attribute and urban context. Future work should evaluate cross-city transfer, broader attribute taxonomies, and adaptive VLM querying based on expected information gain. We release the resulting multi-source dataset and benchmark to support further research on scalable and reliable building understanding.

{\small
\bibliographystyle{ieee_fullname}
\bibliography{egbib}
}

\end{document}